\documentclass[11pt,a4paper]{article}

\usepackage[utf8]{inputenc}
\usepackage[T1]{fontenc}
\usepackage[margin=2.5cm]{geometry}
\usepackage{amsmath,amsthm,amsfonts,amssymb}
\usepackage{graphicx}
\usepackage{booktabs}
\usepackage[shortlabels]{enumitem}
\usepackage{xcolor}
\usepackage[colorlinks=true,linkcolor=blue!50!black,citecolor=blue!50!black,urlcolor=blue!50!black]{hyperref}

\DeclareGraphicsExtensions{.pdf,.png,.jpg,.eps}
\numberwithin{equation}{section}
\newtheorem{theorem}{Theorem}[section]
\newtheorem{lemma}[theorem]{Lemma}
\newtheorem{proposition}[theorem]{Proposition}

\theoremstyle{definition}

\theoremstyle{remark}
\newtheorem{remark}[theorem]{Remark}

\providecommand{\citep}{\cite}

\newcommand{\blambda}{{\boldsymbol \lambda}}
\def\by{{\boldsymbol y}}
\def\bA{{\boldsymbol A}}
\def\bK{{\boldsymbol K}}
\def\bS{{\boldsymbol S}}
\def\bC{{\boldsymbol C}}

\def\bm{{\boldsymbol m}}

\def\bz{{\boldsymbol z}}

\def\be{{\boldsymbol e}}
\def\bv{{\boldsymbol v}}
\def\bt{{\boldsymbol t}}

\def\bx{{\boldsymbol x}}

\def\cL{{\mathcal L}}
\def\cK{{\mathcal K}}

\def\bbI{{\mathbb I}}

\def\bbR{{\mathbb R}}

\def\blambda{{\boldsymbol \lambda}}
\DeclareMathOperator*{\argmin}{arg\,min}
\DeclareMathOperator{\sech}{sech}
\def\bone{{\boldsymbol 1}}
\def\bzero{{\boldsymbol 0}}
\def\bD{{\boldsymbol D}}

\title{Entropic Deconvolution}

\author{Argimiro Arratia\thanks{Corresponding author.
  Soft Computing Research Group (SOCO) at Intelligent Data Science and
  Artificial Intelligence Research Center, Department of Computer Science,
  Universitat Polit\`ecnica de Catalunya, Barcelona, Spain.
  E-mail: \href{mailto:argimiro.arratia@upc.edu}{argimiro.arratia@upc.edu}}
\and Henryk Gzyl\thanks{Center for Finance, IESA School of Business,
  Caracas, Venezuela.
  E-mail: \href{mailto:henryk.gzyl@iesa.edu.ve}{henryk.gzyl@iesa.edu.ve}}}

\date{}

\hypersetup{pdftitle={Entropic Deconvolution},pdfauthor={A. Arratia and H. Gzyl}}

\begin{document}

\maketitle

\begin{abstract}
We present a deconvolution method for signals and images that does not rely
on the discrete Fourier transform. Signal and noise are confined to boxes and
are recovered jointly as the minimizer of a separable
Fermi--Dirac entropy subject to the exact data constraint
$\bA\bx+\be=\by$. The solution is given explicitly in terms of a Lagrange
multiplier obtained from an unconstrained minimization problem, and lies
inside the constraint box when the problem is consistent. To second order, the
method coincides with Tikhonov regularization, with the regularization
parameter determined by the widths of the boxes, and it is a convergent
regularization method under a suitable parameter choice. Since $\bA$ need not
be diagonalized, the method applies unchanged to non-periodic boundaries,
space-variant blur and incomplete data. Comparisons with five classical
methods show that it is most effective when many components lie at the
bounds, for band-limited and incomplete data, and for bounded noise.
\end{abstract}

\medskip
\noindent{\raggedright\textbf{Keywords:} deconvolution $\cdot$ maximum entropy $\cdot$
Fermi--Dirac entropy $\cdot$ box constraints $\cdot$ Tikhonov regularization
$\cdot$ ill-posed problems\par}


\section{Introduction and problem setting}

The simplest version of discrete signal deconvolution with noisy data consists of finding
$\bx\in\bbR^N$ such that
\begin{equation}\label{dec1}
y(n)=\sum_{m=0}^{N-1} K(n-m)\,x(m)+e(n),\qquad n=0,1,\dots,N-1.
\end{equation}
The $e(n)$, $n=0,1,\dots,N-1$,  denotes an additive measurement noise and $y(n)$, $n= 0, 1,\dots,$ $N-1$, stands for the observed
signal. The standard approach to solving \eqref{dec1} is to use the discrete Fourier transform (DFT). For that it is customarily 
supposed that $\bx$, the kernel $\bK$ and the noise $e(n)$ are the restrictions to $\{0,1,\dots,N-1\}$ of periodic sequences of period $N,$ so
that the index $n-m$ in \eqref{dec1} is understood modulo $N$. The statistical nature of the noise depends 
on the intended application.

We define the discrete Fourier transforms (DFT) by:
\begin{equation}\label{FT1}
\hat{x}(k)= \sum_{n=0}^{N-1}x(n)\,e^{-2\pi i kn/N},\qquad\hat{K}(k)= \sum_{n=0}^{N-1}K(n)\,e^{-2\pi i kn/N},
\qquad k=0,1,\dots,N-1,
\end{equation}
and similarly for $\hat{e}(k)$ and $\hat{y}(k)$. The inverse transform is
\begin{equation}\label{FT2}
x(n)= \frac{1}{N}\sum_{k=0}^{N-1}\hat{x}(k)\,e^{2\pi i kn/N},\qquad
K(n)= \frac{1}{N}\sum_{k=0}^{N-1}\hat{K}(k)\,e^{2\pi i kn/N}.
\end{equation}
Taking the DFT of \eqref{dec1}, the convolution theorem turns it into the simple arithmetical problem
\begin{equation}\label{dec2}
\hat{K}(k)\hat{x}(k)+\hat{e}(k)=\hat{y}(k)\qquad\mbox{or equivalently}\qquad
\hat{x}(k)=\frac{1}{\hat{K}(k)}\Big(\hat{y}(k)-\hat{e}(k)\Big),
\end{equation}
the two forms being equivalent on the set $\{k:\hat{K}(k)\neq 0\}$. For a band-limited kernel, for
which $\hat K(k)=0$ outside a band, the second form makes no sense: the data carry no information
whatsoever about $\hat x(k)$ outside the band.

Thus, in principle, the DFT approach to solve \eqref{dec1} reduces to computing the inverse Fourier
transform of \eqref{dec2}. But the life of the applied mathematician is not that easy. Since noise 
is unknown, one actually computes $\hat y(k)/\hat K(k)=\hat x(k)+\hat e(k)/\hat K(k)$, and wherever
$|\hat K(k)|$ is small compared to $|\hat e(k)|$ the noise is amplified without control. The
relevant quantity is the ratio $\max_k|\hat K(k)|/\min_k|\hat K(k)|$, that is, the condition number of
the problem: when it is large the problem is ill-conditioned, and when $\min_k|\hat K(k)|=0$ it is
ill-posed. We refer to \cite{Bertero2022} for the analysis and the classical remedies, based on the
Fourier transform (inverse, truncated and Tikhonov/Wiener filters) and on iterative methods, and for
many interesting examples of the different sources of instability.

\subsection{Aims and scope}\label{sec:aims}

The aim of this work is to present a method with the following features.
\begin{enumerate}[(i)]
\item \emph{It does not require diagonalizing the forward operator.} The DFT solution \eqref{dec2}
and its regularized variants rely on the fact that a circulant matrix is diagonalized by the DFT \eqref{FT1}.
The method proposed below uses the forward operator $\bA$ and its transpose only through
matrix--vector products, and all computations are in real arithmetic. When $\bA$ is circulant these
products may (and, for efficiency, should) be computed with the FFT in $O(N\log N)$ operations, but
nothing in the method depends on circulant structure. Therefore it applies without change to
non-periodic (e.g.\ zero or reflective) boundary conditions, which avoid the wrap-around artifacts
of the periodic model \citep{Hansen2006}, to space-variant blur, and to incomplete data, where only a
subset of the samples $y(n)$ is observed (Section~\ref{sec:incomplete}).
\item \emph{It incorporates box constraints on the signal.} 
Let us note that box constraints are natural to begin with since in most applications the
square norm $\|\bx\|= \big(\sum_nx(n)^2\big)^{1/2}$ can be thought of as an ``energy'', 
and it implies that $|x(n)|\leq \|\bx\|,$ then box constraints come in naturally.
Even though box constraints can also be handled by
projected iterative methods such as projected Landweber \citep{Eicke1992,Bertero2022}, and positivity
by the Richardson--Lucy/EM algorithm \citep{Richardson1972,Lucy1974}, the distinctive feature of our approach
is that the constraint is built into the objective function, so that the problem is reduced to the
unconstrained minimization of a smooth, strictly convex function of $N$ variables; that the solution
lies strictly inside the box; and that the solution is given in closed form in terms of  a Lagrange multiplier
that minimizes an appropriate dual of the entropy function.
\item \emph{It returns a decomposition of the data into signal and noise  in a
prescribed box.} The method produces $\be^*$ together with $\bx^*$, with $\bA\bx^*+\be^*=\by$ exactly
and $\be^*\in(c,d)^N$. Note that the residual $\be^*=\by-\bA\bx^*$ explains how the entropic method splits
the data into signal and noise and $\be^*$ should not be read as an independent estimate of the noise realization. 
 To what extent $\be^*$ resembles
the true noise (e.g.\ in correlation and in power spectrum) is an empirical question addressed in
Section~\ref{sec:robust}: for exactly bounded noise $\be^*$ correlates with the true noise better
than the Tikhonov residual, while for Gaussian noise it also absorbs part of the signal.
\end{enumerate}
The method also has a single, interpretable tuning mechanism: as shown in Section~\ref{sec:interp},
the ratio of the widths of the noise box and the signal box plays the role of the Tikhonov
regularization parameter.

\subsection{Related work}\label{sec:related}

As motivational work consider \cite{Olden81} and \cite{Dimri92} for a variety of Fourier and non-Fourier based 
techniques in earth sciences. Consider \cite{Moham15} for a survey of non-entropy based methods to determine cell types
in complex cell systems. For an application of deconvolution in statistics consider \cite{Kap14}. An interesting problem is that of blind deconvolution, which occurs when the matrix $\bA$ is unknown. See \cite{Levin11} for a review.

Maximum entropy methods for inverse problems in general and image restoration in particular have a long history, 
starting with \cite{Frieden1972}, \cite{GullDaniell1978} and \cite{SkillingBryan1984}; see
\cite{Narayan1986} for a review in the astronomical context, and \cite{Zhu98} for an application of the
method of maximum entropy to determine a distribution in the class of images thought of as realizations of 
a Gibbsian random field. In those works the (Shannon) entropy of a positive image is maximized subject to a $\chi^2$ 
constraint on the residual. The formulation
adopted here, in which the solution is the mean of a maximum entropy probability on a set of
admissible values, is the method of \emph{maximum entropy in the mean} (MEM), introduced in
crystallography by \cite{Navaza1985} and studied systematically by \cite{GamboaGassiat1997}; see
also \cite{LeBesnerais1999}, who analyze the family of entropies generated by different reference
measures and also treat the noise as an additional unknown, and \cite{Gzyl2011} for inverse problems in general, 
and \cite{Rioux21} for an application of maximum entropy in the mean to image deblurring. 
Our approach departs from this line of work, and it consists of minimizing a strictly convex function $\Psi$
subject to \eqref{dec1}, or its noisy version \eqref{dec3} as constraint. The objective function $\Psi$ will be defined
 directly on the set of box constraints, and it is not an entropy in the standard sense for it is not defined on a set
of probabilities. It can be thought of as a probability inasmuch as we can think of, say, $(x-a)/(b-a)$ as the probability that a point chosen at random in $(a,b)$ falls inside $(a,x).$ 

The nonlinear variational approach that we propose applies in settings where the classical Fourier approach does not apply,
and it yields the Tikhonov/Wiener filtering (Section~\ref{sec:interp}) when the entropy function is considered up to the second order.

Among the standard methods the closest relatives are Tikhonov regularization
\citep{Tikhonov1977,Engl1996}, of which the present method is a nonlinear, box-respecting
extension; projected Landweber \citep{Eicke1992}, which also enforces convex constraints; and, for
the extrapolation of missing frequencies, the Gerchberg--Papoulis algorithm
\citep{Gerchberg1974,Papoulis1975}. Edge-preserving methods such as total variation
\citep{Rudin1992} rest on a different prior and are expected to outperform the present method on
piecewise-constant images; Richardson--Lucy is better matched to photon-limited (Poisson) data.

\bigskip

The remainder of the paper is organized as follows. Section~\ref{sec:entropic}
reformulates the problem in algebraic terms and introduces the Fermi--Dirac entropies on the
signal and noise boxes and their Legendre--Fenchel conjugates, establishes the
feasibility condition under which the problem has a unique solution in the
interior of the constraint set (Proposition~\ref{P:exist}), and gives an explicit
representation of the solution in terms of the minimizer of an unconstrained,
smooth and strictly convex dual function (Theorem~\ref{sol}).
Section~\ref{sec:interp} relates the method to classical regularization: to
second order it coincides with Tikhonov regularization, and with the Wiener
filter when $\bA$ is circulant, with the regularization parameter fixed by the
widths of the boxes; beyond that regime it acts as a locally re-weighted
Tikhonov scheme. 
It also shows that the method is a convergent regularization method
(Theorem~\ref{thm:reg}): as the noise vanishes and the noise box shrinks,
the solutions converge to the minimum-entropy solution of the exact equation,
under a parameter-choice condition that is the analogue of the classical
conditions $\alpha\to0$, $\delta^2/\alpha\to0$ for Tikhonov regularization.
The same section discusses the meaning of the recovered noise,
pixel-dependent default images, and incomplete data.
Section~\ref{sec:numerics} describes the numerical implementation, and
Section~\ref{sec:experiments} compares the method with Tikhonov/Wiener filtering,
projected Landweber, Richardson--Lucy, total variation and Gerchberg--Papoulis on
synthetic signals and images. Section~\ref{sec:conclusion} contains our conclusions, and the
Appendix derives, through the Bregman divergence of the entropy, the comparison
inequalities that underlie the quadratic approximation of Section~\ref{sec:interp}.

\section{Problem formulation and the entropic approach}\label{sec:entropic}

\subsection{Algebraic formulation}

The first step consists of restating problem \eqref{dec1} as: find $\bx\in[a,b]^N$ such that
\begin{equation}\label{dec3}
\bA\bx+\be=\by.
\end{equation}
In the periodic case the matrix $\bA$ is related to $\{K(n):n=0,1,\dots,N-1\}$ as follows:
\begin{equation}\label{circ}
\bA = \begin{pmatrix} K(0) & K(N-1)&\cdots& K(1)\\
				K(1)& K(0)&\cdots& K(2) \\
                      \vdots& \vdots&\ddots&\vdots\\
				K(N-1)& K(N-2)&\cdots&K(0)\end{pmatrix}.
\end{equation}
Thus in algebraic form the finite dimensional convolution problem becomes a linear system with a
circulant matrix. 
For images $X\in\bbR^{n_1\times n_2}$ we set $\bx=\mathrm{vec}(X)\in\bbR^N$,
$N=n_1n_2$, stacking the columns of $X$; the same applies to $\by$ and $\be$.
Periodic two-dimensional convolution then corresponds to a block-circulant
matrix with circulant blocks, diagonalized by the two-dimensional DFT, and
non-periodic boundary conditions to block-Toeplitz matrices with Toeplitz
blocks \citep{Hansen2006}. 
The essential property of $\bA$ is that it is diagonalized by the DFT, its
eigenvalues being $\{\hat{K}(k):k=0,1,\dots,N-1\}$, while those of $\bA^t$ are
$\{\overline{\hat K(k)}\}$ (for real $K$). 
Therefore the ill-posed nature of the problem is still present in
our approach. We stress that for other types of matrix $\bA$,  Toeplitz (or block Toeplitz in 2D) rather than circulant, 
possibly rectangular in the case of incomplete data, none of what follows changes. The convex optimization approach that
we propose is motivated by the box constraints imposed on the problem.
From now on, we switch to the common notation of linear algebra, and label the components of the
vectors by $n=1,2,\dots,N$ and the components of an $N\times N$-matrix by $i,j$ 
with $1\leq i,j\leq N$.

Even though below we consider uniform box constraints $\bx\in [a,b]^N$ and $\be\in [c,d]^N$, these
can be replaced by $\bx\in \prod_j[a_j,b_j]$ and $\be\in \prod_j[c_j,d_j]$ as any particular
application may require; for example, a time signal with a known envelope. 
All results below hold componentwise, so there is no loss of generality in
this choice of setup. Typical choices are $[a,b]$ equal to the physical range of the signal (e.g.\
$[0,1]$ for a transmittance, $[0,255]$ for an 8-bit image) and $c=-d$ with $d=\kappa\sigma$,
for Gaussian noise of standard deviation $\sigma$. Since the box must contain the largest of the $N$
noise samples for the problem to be feasible (Proposition~\ref{P:exist}), we take
$\kappa=\sqrt{2\ln N}$ rather than the customary $\kappa\approx3$, which is too small for
$N\gtrsim10^4$ (Section~\ref{sec:robust}). 
For quantization noise with step $\Delta$
the choice $d=-c=\Delta/2$ is exact rather than a modeling approximation.

Since our aim is to solve \eqref{dec3} in $\bx$ and $\be$ given the data $\by,$ we restate it as
\begin{equation}\label{prob1}
\bA_e\bz = \by\qquad\mbox{where}\qquad\bA_e=[\bA\;\;\bbI_N]\qquad\mbox{and}\qquad\bz=\begin{bmatrix}\bx\\ \be\end{bmatrix}.
\end{equation}
Introduce $\cK=\cK_s\times\cK_n$, where $\cK_s=[a,b]^N$ denotes the constraints on the signal and
$\cK_n=[c,d]^N$ the constraints on the noise. The approach we propose consists of solving the
variational problem: 
\begin{equation}\label{vprob1}
\mbox{Find}\qquad\bz^* = \argmin\{\Psi(\bz)\,|\, \bA_e\bz=\by,\;\bz\in\cK\}.
\end{equation}
Here $\Psi(\bz)=\Psi_s(\bx)+\Psi_n(\be)$ is the strictly convex function on $\cK$ defined in
\eqref{obj3.1}--\eqref{obj3.2} below. Under the feasibility condition of
Proposition~\ref{P:exist}, problem \eqref{vprob1} has a unique solution, which lies in the interior
of $\cK$; its first $N$ components represent the recovered signal and its last $N$ components the residual $\be^*$.

There is an interpretative twist to \eqref{prob1}. If the size of the constraint box is misspecified, the datum $\by$ may not be in $\bA_e(int(\cK)).$ 
In this case the noise may play the role of a slack variable and increasing $d$ makes the problem consistent as required in Proposition~\ref{P:exist}.

\subsection{The objective function and its dual}
We shall consider a simple form for $\Psi$ which makes all analytical aspects easy to deal with.
Begin with:
\begin{lemma}\label{L1}
Consider $\psi: [a,b]\to\bbR$ and its Legendre--Fenchel conjugate $\phi:\bbR\to\bbR$ defined by
\begin{gather}
\psi(s)=\frac{s-a}{b-a}\ln\frac{s-a}{b-a}+\frac{b-s}{b-a}\ln\frac{b-s}{b-a}, \label{obj1.1}\\
\phi(t)= \ln\Big(e^{at} + e^{bt}\Big), \label{obj1.2}
\end{gather}
with the convention $0\ln0=0$. The functions $\psi$ and $\phi$ are strictly convex and infinitely
differentiable in the interior of their domains, and satisfy
\begin{gather}
 \psi(s)= \sup\{st -\phi(t)\,|\, t\in\bbR \},  \label{obj2.1}\\
\phi(t)= \sup\{st -\psi(s)\,|\, s\in [a,b] \}.  \label{obj2.2}
\end{gather}
Moreover, $\psi':(a,b)\to\bbR$ and $\phi':\bbR\to(a,b)$ are bijections, inverse to each other:
$t=\psi'(s)$ if and only if $s=\phi'(t)$. Explicitly, with $m=(a+b)/2$ and $h=(b-a)/2$,
\begin{gather}
\phi(t)= mt+\ln\big(2\cosh(ht)\big),\qquad
\phi'(t)=\frac{ae^{at}+be^{bt}}{e^{at}+e^{bt}}=m+h\tanh(ht), \label{tanh}\\
\phi''(t)=h^2\sech^2(ht)=\big(\phi'(t)-a\big)\big(b-\phi'(t)\big),\qquad
\psi'(s)=\frac{1}{b-a}\ln\frac{s-a}{b-s}. \label{phi2}
\end{gather}
\end{lemma}
\begin{proof}
Write $p=(s-a)/(b-a)\in[0,1]$, so that $\psi(s)=p\ln p+(1-p)\ln(1-p)$. For fixed $s\in(a,b)$ the
function $t\mapsto st-\phi(t)$ is strictly concave and its derivative vanishes when
$e^{bt}/(e^{at}+e^{bt})=p$, i.e.\ at $t=\psi'(s)$; substituting gives \eqref{obj2.1}. The remaining
identities follow by direct computation (multiply numerator and denominator of $\phi'$ by
$e^{-mt}$), and \eqref{obj2.2} follows from \eqref{obj2.1} by the Fenchel--Moreau theorem
\citep{Borwein2000}.
\end{proof}

Note that $\phi'(t)\to b$ as $t\to +\infty$ and $\phi'(t)\to a$ as $t\to-\infty.$ This explains why $\phi'(t)=x$ has a solution only when $a<x<b$ and why the numerical procedures break down when the problem is not consistent.

Note that $\psi$ attains its minimum $-\ln 2$ at the midpoint $s=m$ and its maximum $0$ at the
endpoints; minimizing $\psi$ therefore pulls each component towards the center of its box.
Note also that $\phi''(t)$ is the variance of the two-point probability on $\{a,b\}$ with mean
$\phi'(t)$; it equals $h^2$ at $t=0$ and tends to zero as $s=\phi'(t)$ approaches a bound.

Define now $\Psi_s:[a,b]^N\to \bbR$ and $\Psi_n:[c,d]^N\to \bbR$ by
\begin{gather}
 \Psi_s(\bx)= \sum_{j=1}^N\frac{x_j-a}{b-a}\ln\frac{x_j-a}{b-a}+\frac{b-x_j}{b-a}\ln\frac{b-x_j}{b-a}, \label{obj3.1}\\
\Psi_n(\be)= \sum_{j=1}^N\frac{e_j-c}{d-c}\ln\frac{e_j-c}{d-c}+\frac{d-e_j}{d-c}\ln\frac{d-e_j}{d-c}. \label{obj3.2}
\end{gather}
The subscripts ``$s$'' and ``$n$'' stand for signal and noise, respectively. Their Legendre--Fenchel
conjugates $\Phi_s:\bbR^N\to\bbR$ and $\Phi_n:\bbR^N\to \bbR$ are
\begin{gather}
\Phi_s(\bt) = \sum_{j=1}^N\ln\Big(e^{at_j} + e^{bt_j}\Big), \label{obj4.1}\\
\Phi_n(\bv) = \sum_{j=1}^N\ln\Big(e^{cv_j} + e^{dv_j}\Big). \label{obj4.2}
\end{gather}
We write $m_s=(a+b)/2$, $h_s=(b-a)/2$, $m_n=(c+d)/2$, $h_n=(d-c)/2$. The many-dimensional version of
Lemma~\ref{L1} is:
\begin{theorem}\label{T1}
The functions $\Psi_s$, $\Psi_n$, $\Phi_s$ and $\Phi_n$ defined in \eqref{obj3.1}, \eqref{obj3.2},
\eqref{obj4.1} and \eqref{obj4.2} are strictly convex, infinitely differentiable in the interior of
their domains, and related by
\begin{gather}
 \Psi_s(\bx)= \sup\{\langle\bx,\bt\rangle -\Phi_s(\bt)\,|\, \bt\in\bbR^N \},   \label{obj5.1}\\
\Phi_s(\bt)= \sup\{\langle\bx,\bt\rangle -\Psi_s(\bx)\,|\, \bx\in [a,b]^N \}.  \label{obj5.2}
\end{gather}
And, mutatis mutandis, for the objective function of the noise:
 \begin{gather}
 \Psi_n(\be)= \sup\{\langle\be,\bv\rangle -\Phi_n(\bv)\,|\, \bv\in\bbR^N \},   \label{obj5.3}\\
\Phi_n(\bv)= \sup\{\langle\be,\bv\rangle -\Psi_n(\be)\,|\, \be\in [c,d]^N \}.  \label{obj5.4}
 \end{gather}
Moreover, $\nabla\Psi_s:(a,b)^N\to\bbR^N$ and $\nabla\Phi_s:\bbR^N\to(a,b)^N$ are bijections, inverse
to each other:
\begin{equation}\label{grad1}
\bt=\nabla\Psi_s(\bx)\quad\Longleftrightarrow\quad\bx=\nabla\Phi_s(\bt),
\qquad\mbox{with}\qquad \big(\nabla\Phi_s(\bt)\big)_j=m_s+h_s\tanh(h_st_j),
\end{equation}
and similarly for $\nabla\Psi_n:(c,d)^N\to\bbR^N$ and $\nabla\Phi_n:\bbR^N\to(c,d)^N$.
\end{theorem}
The proof follows from Lemma~\ref{L1}, since all four functions are sums of functions of one
variable.

\subsection{Solution of the variational problem}

\begin{proposition}\label{P:exist}
Problem \eqref{vprob1} has a solution in the interior of $\cK$ if and only if
\begin{equation}\label{feas}
\by\in\bA_e\big(\mathrm{int}\,\cK\big)=\bA(a,b)^N+(c,d)^N,
\end{equation}
that is, if and only if there is $\bx_0\in(a,b)^N$ with $\by-\bA\bx_0\in(c,d)^N$. In that case the
solution is unique.
\end{proposition}
\begin{proof}
Uniqueness follows from the strict convexity of $\Psi$. Suppose \eqref{feas} holds, with
$\by=\bA_e\bz_0$, $\bz_0\in\mathrm{int}\,\cK$, and consider the function $\Sigma$ defined in
\eqref{dualent} below. Writing $\Phi=\Phi_s\oplus\Phi_n$, we have
$\Sigma(\blambda)=\Phi(\bA_e^t\blambda)-\langle\bA_e^t\blambda,\bz_0\rangle$. For a single
coordinate with $s_0\in(a,b)$, since $\phi(t)\geq\max(at,bt)$,
$$\phi(t)-s_0t\;\geq\;\delta|t|,\qquad \delta=\min(b-s_0,\,s_0-a)>0.$$
Summing over all $2N$ coordinates of $\bA_e^t\blambda=(\bA^t\blambda,\blambda)$ and discarding the
(nonnegative) signal terms gives $\Sigma(\blambda)\geq\delta_0\|\blambda\|_1$ for some $\delta_0>0$.
Hence $\Sigma$ is coercive, and being strictly convex it has a unique minimizer $\blambda^*$. By
Theorem~\ref{sol} below, $\bz^*=\nabla\Phi(\bA_e^t\blambda^*)$ lies in $\mathrm{int}\,\cK$ and
solves \eqref{vprob1}. Conversely, a solution in $\mathrm{int}\,\cK$ satisfies $\bA_e\bz^*=\by$,
which is \eqref{feas}.
\end{proof}

In practice, \eqref{feas} says that the noise box must be wide enough for the data to be explained
by an admissible signal. If it is too narrow, $\Sigma$ is unbounded below and any minimization
algorithm diverges; this is the first diagnostic to check in applications.

We have introduced enough notation to tackle \eqref{vprob1}. The statement is:
\begin{theorem}\label{sol}
Assume \eqref{feas}. The solution to the variational problem \eqref{vprob1} is given by
\begin{gather}
x^*_n = \frac{ae^{a(\bA^t\blambda^*)_n}+be^{b(\bA^t\blambda^*)_n}}{e^{a(\bA^t\blambda^*)_n}+e^{b(\bA^t\blambda^*)_n}}
=m_s+h_s\tanh\big(h_s(\bA^t\blambda^*)_n\big), \label{repsol1.1}\\
e^*_n = \frac{ce^{c\lambda^*_n}+de^{d\lambda^*_n}}{e^{c\lambda^*_n}+e^{d\lambda^*_n}}
=m_n+h_n\tanh\big(h_n\lambda^*_n\big). \label{repsol1.2}
\end{gather}
The vector $\blambda^*\in\bbR^N$ is the Lagrange multiplier, found by minimizing the strictly convex
function
\begin{equation}\label{dualent}
\Sigma(\blambda,\by) = \Phi_s(\bA^t\blambda)+\Phi_n(\blambda) -\langle\blambda,\by\rangle,
\end{equation}
and $\min_{\bz}\{\Psi(\bz)\,|\,\bA_e\bz=\by,\,\bz\in\cK\}=-\min_{\blambda}\Sigma(\blambda,\by)$.
\end{theorem}
\begin{proof}
Instead of referring to an optimization book, like \cite{Borwein2000}, let us sketch the standard
calculus approach. Form the Lagrangian
$$\cL(\bz,\blambda)=\Psi(\bz)-\langle\blambda,\bA_e\bz-\by\rangle$$
and differentiate with respect to $\bx$, $\be$ and $\blambda$ to obtain the first order conditions
for $(\bz^*,\blambda^*)$ to be an extremal point. Since $\bA_e^t\blambda=(\bA^t\blambda,\blambda)$,
\begin{gather}
\nabla\Psi_s(\bx^*)-\bA^t\blambda^*=0 \qquad\Longleftrightarrow\qquad\bx^*=\nabla\Phi_s(\bA^t\blambda^*), \label{kkt1}\\
\nabla\Psi_n(\be^*)-\blambda^*=0 \qquad\Longleftrightarrow\qquad\be^*=\nabla\Phi_n(\blambda^*), \label{kkt2}\\
\bA_e\bz^*-\by=0\qquad\Longleftrightarrow\qquad\bA\bx^*+\be^*=\by. \label{kkt3}
\end{gather}
In the right hand sides of \eqref{kkt1} and \eqref{kkt2} we made use of \eqref{grad1}. Inserting them
in \eqref{kkt3} we obtain
$$\bA\nabla\Phi_s(\bA^t\blambda^*)+\nabla\Phi_n(\blambda^*)-\by =\nabla_{\blambda}\Sigma(\blambda^*,\by)=0,$$
so $\blambda^*$ is the (unique) critical point, hence the minimizer, of the strictly convex function
$\Sigma$. Finally, $\inf_{\bz\in\cK}\cL(\bz,\blambda)=\langle\blambda,\by\rangle-\Phi(\bA_e^t\blambda)
=-\Sigma(\blambda,\by)$ by \eqref{obj5.2} and \eqref{obj5.4}, which gives the duality relation.
\end{proof}

The important remark at this point is that, instead of solving the nonlinear system
$\nabla_{\blambda}\Sigma=0$ for the Lagrange multiplier $\blambda^*$, it is easier to obtain it
numerically by minimizing the unconstrained, smooth and strictly convex function
of $N$ variables $\Sigma(\blambda,\by),$ 
using a preconditioned spectral gradient or quasi-Newton (L-BFGS) method
(Section~\ref{sec:numerics}).

\subsection{Why is the solution an interior point?}
Clearly the explicit representations \eqref{repsol1.1} and \eqref{repsol1.2} display the solutions as convex
combinations of the end points of the respective intervals. To understand how that comes about notice that on the one hand,
 $\bA^t\blambda$ is in $Ker(\bA)^\perp$ for any $\blambda\in\bbR^N,$ and on the other hand, that $\nabla_{\bt}\Phi:\bbR^N\to (a,b)^N.$ That is $\nabla_{\bt}\Phi$ is a non-linear bijection from $Ker(\bA)^\perp$ onto the interior of the constraint set, minimizing $\Sigma(\blambda,\by)$ chooses the point that satisfies the data. A similar reasoning applies to the determination of the noise. 
We add that if we happen to know the value of a given component, say $x_{j_o},$ a simple notational extension of the method
and a glance at \eqref{repsol1.1}, yields that when $a_{j_o}\to x_{j_o}$ and $b_{j_o}\to x_{j_o},$ the given solution is recovered. 
So this minimal consistency test is passed.

%

\section{Interpretation and relation to classical methods}\label{sec:interp}

\subsection{Linearization: Tikhonov regularization and the Wiener filter}\label{sec:tikhonov}

Expanding $\psi$ to second order about the midpoint $m$ of its box gives
$\psi(s)=-\ln 2+(s-m)^2/(2h^2)+O\big((s-m)^4\big)$. Replacing $\Psi_s$ and $\Psi_n$ in \eqref{vprob1}
by these quadratic approximations, problem \eqref{vprob1} becomes
$$\min\Big\{\frac{\|\bx-m_s\bone\|^2}{h_s^2}+\frac{\|\be-m_n\bone\|^2}{h_n^2}\;\Big|\;\bA\bx+\be=\by\Big\},$$
and eliminating $\be=\by-\bA\bx$,
\begin{equation}\label{tikh}
\bx_{\rm lin}=\argmin_{\bx}\Big\{\big\|\bA\bx-(\by-m_n\bone)\big\|^2+\alpha\,\|\bx-m_s\bone\|^2\Big\},
\qquad \alpha=\frac{h_n^2}{h_s^2}=\Big(\frac{d-c}{b-a}\Big)^2.
\end{equation}
Equivalently, expanding $\Sigma$ to second order about $\blambda=\bzero$, where
$\nabla^2\Sigma=h_s^2\bA\bA^t+h_n^2\bbI_N$, one obtains
\begin{equation}\label{tikh2}
\bx_{\rm lin}=m_s\bone+\bA^t\big(\bA\bA^t+\alpha\bbI_N\big)^{-1}\big(\by-m_s\bA\bone-m_n\bone\big),
\qquad \be_{\rm lin}=\by-\bA\bx_{\rm lin}.
\end{equation}
That is, \emph{to second order the entropic method is Tikhonov regularization}
\citep{Tikhonov1977,Engl1996} with default solution $m_s\bone$ (the midpoint of the signal box), and
with regularization parameter fixed by the ratio of the widths of the two boxes.

When $\bA$ is circulant and $m_n=0$ (a symmetric noise box), \eqref{tikh} is diagonalized by the DFT.
Writing $\tilde\bx=\bx-m_s\bone$ and $\tilde\by=\by-m_s\bA\bone$, we get
\begin{equation}\label{wiener}
\hat{\tilde x}_{\rm lin}(k)=\frac{\overline{\hat K(k)}}{|\hat K(k)|^2+\alpha}\;\hat{\tilde y}(k),
\qquad k=0,1,\dots,N-1,
\end{equation}
which is precisely the Tikhonov filter for deconvolution discussed by \cite{Bertero2022}. Since
$h_s^2$ and $h_n^2$ are the variances of the two-point reference measures, $\alpha$ is the ratio of
the noise variance to the signal variance, so that \eqref{wiener} is also the Wiener filter for white
signal and white noise with these variances. For example, for an image in $[0,255]$ with Gaussian
noise of standard deviation $\sigma=5$ and $d=-c=3\sigma$, one gets $\alpha=(30/255)^2\approx0.014$; 
the safer choice $\kappa=\sqrt{2\ln N}$ of
Section~\ref{sec:entropic} gives $\alpha\approx0.030$ for a $128\times128$ image.

Two consequences should be stressed.
\begin{enumerate}[(a)]
\item The choice of the boxes is not only a modeling statement but also a choice of the
regularization parameter. This makes the parameter interpretable, and in many applications removes
the need to tune it. On the other hand, the bounds and the amount of regularization are coupled. If
they must be decoupled, one may replace $\Psi_n$ by $\gamma\Psi_n$, $\gamma>0$, whose conjugate is
$\gamma\Phi_n(\cdot/\gamma)$; all results above carry over, and in the linear regime
$\alpha=h_n^2/(\gamma h_s^2)$. A discrepancy-type rule \citep{Engl1996} can then be used to select
$\gamma$. For Gaussian noise this decoupling is in fact necessary: a feasible box has half-width
$\kappa\sigma$ with $\kappa\approx\sqrt{2\ln N}$, which inflates $\alpha$ by roughly $\kappa^2$
(Section~\ref{sec:experiments}).
\item In the regime where \eqref{tikh2} is a good approximation, namely when the Tikhonov solution
lies well inside the box, the entropic solution essentially coincides with the Tikhonov/Wiener
solution and no gain should be expected. The advantages of the method arise in the nonlinear regime
discussed next.
\end{enumerate}

\subsection{The nonlinear regime: a locally re-weighted Tikhonov scheme}

Section~\ref{sec:tikhonov} showed that the entropic and the Tikhonov solutions
coincide to second order about the midpoints of the boxes. The purpose of this
section is to show that 
away from the
midpoints the entropic method still proceeds by Tikhonov-type steps, but with a
regularization that adapts, component by component, to the current estimate.
This explains both why the two methods agree when the bounds are inactive and
where and why they differ when the bounds are active.

Consider Newton's method applied to the dual function $\Sigma$. By \eqref{phi2},
its Hessian is
\begin{equation}\label{hess}
\nabla^2_{\blambda}\Sigma=\bA\bD_s\bA^t+\bD_n,\qquad
\bD_s=\mathrm{diag}\big((x_j-a)(b-x_j)\big),\quad
\bD_n=\mathrm{diag}\big((e_j-c)(d-e_j)\big),
\end{equation}
where $\bx=\nabla\Phi_s(\bA^t\blambda)$ and $\be=\nabla\Phi_n(\blambda)$ are the
current primal iterates. Since, again by \eqref{phi2}, a change $\delta\blambda$
of the multiplier produces the primal changes $\delta\bx=\bD_s\bA^t\delta\blambda$
and $\delta\be=\bD_n\delta\blambda$ to first order, the Newton step for the
residual $\boldsymbol r=\bA\bx+\be-\by$ gives
\begin{equation}\label{newton-tikh}
\delta\bx=-\bD_s\bA^t\big(\bA\bD_s\bA^t+\bD_n\big)^{-1}\boldsymbol r,
\end{equation}
which is the solution of the generalized least-squares (Tikhonov) problem
$$\min\big\{\langle\delta\bx,\bD_s^{-1}\delta\bx\rangle+
\langle\delta\be,\bD_n^{-1}\delta\be\rangle\;\big|\;
\bA\,\delta\bx+\delta\be=-\boldsymbol r\big\}.$$
With $\bD_s=h_s^2\bbI_N$ and $\bD_n=h_n^2\bbI_N$, which are their values at
$\blambda=\bzero$, \eqref{newton-tikh} is exactly the Tikhonov solution
\eqref{tikh2}. In general, each Newton step is a Tikhonov step in which the prior
variance of component $j$, $(x_j-a)(b-x_j)$, is adapted to the current iterate:
it equals $h_s^2$ at the midpoint and vanishes as $x_j$ approaches a bound, so
that components near the bounds are progressively frozen while the remaining
ones are still updated.
At the same time, the map
\eqref{repsol1.1} acts as a smooth saturation, $x_j^*=m_s+h_s\tanh(\cdot)$, so the solution can never
leave the box. This is in contrast with Tikhonov followed by clipping, which ignores the constraint
when fitting the data, and with projected Landweber, which enforces it by a non-smooth projection at
each iteration.

The regime is nonlinear precisely when the Tikhonov solution would violate the bounds: for
high-contrast objects, for pixels near zero or saturation, near edges where the Tikhonov filter
produces Gibbs-type ringing (in particular, negative ringing around point sources on a dark
background), and when frequencies outside the passband of $\hat K$ must be extrapolated. 
Note also that \eqref{hess} is positive definite for every $\blambda$, since $\bD_n$ is: the noise
term makes the dual problem well conditioned even when $\bA\bA^t$ is singular, as in the band-limited
case.

\subsection{The noise free case}
The methodology proposed in Section \ref{sec:entropic} can be applied verbatim to the noise free problem

\begin{equation}\label{nf1}
\bA\bx=\by
\end{equation}

simply by dropping all reference to the noise terms. But consistency requires that the noise free case is obtained as a limit of the noisy case when the size of the noise box tends to zero. We may think of \eqref{nf1} as consisting of finding $\bx^\dagger$ such that
$$\bx^\dagger \in \bigcap_{d>0} [-d,d]^N \times [a,b]^N \cap \{\bx\ |\ \bA_e\bx=\by^\dagger\} $$
where $\by^\dagger\in\bA(int(\cK_s)).$ Below we show that the method is consistent, that is, that solution of the noisy case converges to the true solution as the noise vanishes and
the noise box shrinks about the point $\{0\}.$ The proof highlights the relationship between the entropic method and the regularization procedure.

\begin{theorem}\label{thm:reg}
Let $\bx^\dagger\in(a,b)^N$, $\by^\dagger=\bA\bx^\dagger$, and let $\by^\delta$
satisfy $\|\by^\delta-\by^\dagger\|_\infty\le\delta$. For $\delta>0$ choose a
noise box $[-d,d]^N$ with $d=d(\delta)>\delta$ and a weight $\gamma=\gamma(\delta)>0$,
and let $\bx^\delta$ be the signal component of the solution of
\begin{equation}\label{vprob-gamma}
\min\big\{\Psi_s(\bx)+\gamma\,\Psi_n(\be)\;\big|\;\bA\bx+\be=\by^\delta,\;
\bx\in[a,b]^N,\;\be\in[-d,d]^N\big\}.
\end{equation}
\begin{enumerate}[(a)]
\item If $\bA$ is injective, then
$\|\bx^\delta-\bx^\dagger\|\le 2\sqrt N\,d(\delta)/\sigma_{\min}(\bA)$, so
$\bx^\delta\to\bx^\dagger$ whenever $d(\delta)\to0$.
\item In general, if
\begin{equation}\label{param-choice}
d(\delta)\to0\qquad\text{and}\qquad
\gamma(\delta)\,\frac{\delta^2}{d(\delta)^2}\to0\qquad(\delta\to0),
\end{equation}
then $\bx^\delta\to\bx^\dagger_\Psi$, the unique minimizer of $\Psi_s$ over
$F^\dagger=\{\bx\in[a,b]^N:\bA\bx=\by^\dagger\}$. In particular
$\bx^\delta\to\bx^\dagger$ whenever $\bx^\dagger$ is the minimum-entropy solution
of the exact equation, for instance when $F^\dagger=\{\bx^\dagger\}$.
\end{enumerate}
\end{theorem}

\begin{proof}
Problem \eqref{vprob-gamma} has a unique solution $(\bx^\delta,\be^\delta)$: the
objective is continuous (with $0\ln0=0$) and strictly convex on the compact
feasible set, which contains $(\bx^\dagger,\by^\delta-\by^\dagger)$ because
$\|\by^\delta-\by^\dagger\|_\infty\le\delta<d$.

(a) Write $\be=\by^\delta-\by^\dagger$. Then
$\bA(\bx^\delta-\bx^\dagger)=\be-\be^\delta$, and
$\|\be-\be^\delta\|\le\sqrt N(\delta+d)<2\sqrt N d$.

(b) Let $\tilde\bx\in F^\dagger$. The pair $(\tilde\bx,\be)$, with
$\be=\by^\delta-\bA\tilde\bx=\by^\delta-\by^\dagger$, is feasible for
\eqref{vprob-gamma}, hence
\begin{equation}\label{comparison}
\Psi_s(\bx^\delta)\le\Psi_s(\tilde\bx)
+\gamma\big(\Psi_n(\be)-\Psi_n(\be^\delta)\big).
\end{equation}
Each term $\psi_n$ of $\Psi_n$ is symmetric and convex on $[-d,d]$ with minimum
$-\ln2$ at $0$. Hence $\Psi_n(\be^\delta)\ge-N\ln2$ and, since $|e_j|\le\delta$,
$\Psi_n(\be)\le N\psi_n(\delta)=N\big(-\ln2+f(\delta/d)\big)$, where
$$f(r)=\tfrac12\big[(1+r)\ln(1+r)+(1-r)\ln(1-r)\big]
=\sum_{k\ge1}\frac{r^{2k}}{2k(2k-1)}\le r^2\ln2\qquad(0\le r\le1).$$
Therefore \eqref{comparison} gives
\begin{equation}\label{gap}
\Psi_s(\bx^\delta)\le\Psi_s(\tilde\bx)+N\ln2\;\gamma\,\frac{\delta^2}{d^2}.
\end{equation}
Now let $\delta_k\to0$. Since $[a,b]^N$ is compact, a subsequence of
$\bx^{\delta_k}$ converges to some $\bar\bx\in[a,b]^N$. Along it,
$\bA\bx^{\delta_k}=\by^{\delta_k}-\be^{\delta_k}\to\by^\dagger$, because
$\|\be^{\delta_k}\|_\infty<d(\delta_k)\to0$; thus $\bar\bx\in F^\dagger$. By
continuity of $\Psi_s$ and \eqref{param-choice}, \eqref{gap} yields
$\Psi_s(\bar\bx)\le\Psi_s(\tilde\bx)$ for every $\tilde\bx\in F^\dagger$, so
$\bar\bx=\bx^\dagger_\Psi$, which is unique because $\Psi_s$ is strictly convex
and $F^\dagger$ is convex. Since every subsequence has a further subsequence
converging to the same limit, $\bx^\delta\to\bx^\dagger_\Psi$.
\end{proof}

\begin{remark}
Condition \eqref{param-choice} is the exact analogue of the classical conditions
$\alpha\to0$, $\delta^2/\alpha\to0$ for Tikhonov regularization
\citep{Engl1996}: by Section~\ref{sec:tikhonov}, $\alpha=h_n^2/(\gamma h_s^2)$,
which is proportional to $d^2/\gamma$, so $\gamma\delta^2/d^2$ is proportional to
$\delta^2/\alpha$. Two admissible choices are a noise box that shrinks more
slowly than the noise, e.g.\ $d(\delta)=\delta^{\theta}$ with $0<\theta<1$ and
$\gamma$ fixed, and a box proportional to the noise, $d=\kappa\delta$, together
with a weight $\gamma(\delta)\to0$. 
\end{remark}

\subsection{What the recovered noise is}

From \eqref{kkt3}, $\be^*=\by-\bA\bx^*$ is the entropic residual of the recovered signal, whereas in the 
quadratic approximation $\be_{\rm lin}=\alpha(\bA\bA^t+\alpha\bbI_N)^{-1}(\by-m_s\bA\bone)$ when $m_n=0$, which is the
residual for the Tikhonov regularization approach. Note that $\be^*$ contains, besides noise, the components of
the data that the regularization assigns to the noise, e.g.\ high-frequency signal components where
$|\hat K(k)|^2\lesssim\alpha$. Recall that the entropic procedure yields $\be^*\in(c,d)^N$.

\subsection{Default solution and pixel-dependent prior information}\label{sec:default}

Since $\Psi_s$ is minimized at the midpoint of the box, the method pulls each component towards
$m_s$. For images with a dark background ($a=0$ and most pixels near $0$) this bias is undesirable.
It is removed by changing the weights of the reference measure 
(we add a subscript to indicate that it can be done componentwise): for a default value
$\mu_j\in(a,b)$, put $q_j=(\mu_j-a)/(b-a)$ and
\begin{equation}\label{default}
\phi_j(t)=\ln\Big((1-q_j)e^{at}+q_je^{bt}\Big),\qquad
\psi_j(s)=\pi\ln\frac{\pi}{q_j}+(1-\pi)\ln\frac{1-\pi}{1-q_j},\quad \pi=\frac{s-a}{b-a},
\end{equation}
so that $\psi_j$ is a relative entropy, minimized at $s=\mu_j$. All the results above hold with
$\phi$ replaced by $\phi_j$; in the linear regime the default solution becomes $\boldsymbol\mu$ and
the prior variance of component $j$ becomes $q_j(1-q_j)(b-a)^2$. The vector $\boldsymbol\mu$ plays the
role of the prior model in the maximum entropy method of \cite{SkillingBryan1984}; it can be a
constant background level or a smoothed version of the data. The same device applies to the noise.

\subsection{Incomplete data}\label{sec:incomplete}

If only the samples $y(n)$, $n\in\mathcal{O}\subset\{1,\dots,N\}$, $|\mathcal O|=M<N$, are observed,
let $\bS$ be the $M\times N$ matrix selecting the rows in $\mathcal O$. The problem becomes
$\bS\bA\bx+\be=\bS\by$ with $\be\in[c,d]^M$, and everything above applies with $\bA$ replaced by
$\bS\bA$, $\bA_e=[\bS\bA\;\;\bbI_M]$ and $\blambda\in\bbR^M$. 
The same holds for any rectangular
$\bA$, e.g.\ the Toeplitz matrices arising from non-periodic boundary conditions. Missing
frequencies are covered as well: when $\hat K(k)=0$ outside a band, the solution
\eqref{repsol1.1} is not band-limited, because the $\tanh$ map is nonlinear, and the box constraint
provides the information that allows out-of-band extrapolation, as in the Gerchberg--Papoulis
algorithm \citep{Gerchberg1974,Papoulis1975}.

\section{Numerical aspects}\label{sec:numerics}

The gradient of the dual function is
\begin{equation}\label{gradSigma}
\nabla_{\blambda}\Sigma(\blambda,\by)=\bA\bx(\blambda)+\be(\blambda)-\by,\qquad
\bx(\blambda)=\nabla\Phi_s(\bA^t\blambda),\quad\be(\blambda)=\nabla\Phi_n(\blambda),
\end{equation}
so each evaluation costs one product with $\bA^t$ and one with $\bA$ ($O(N\log N)$ with the FFT in
the circulant or Toeplitz case), and $\|\nabla_{\blambda}\Sigma\|$ is exactly the violation of the data
constraint by the current primal iterate, which provides a natural stopping criterion. 
We minimize $\Sigma$ with two first-order methods that use only
\eqref{gradSigma}: the spectral (Barzilai--Borwein) gradient method
\citep{Barzilai1988} with the non-monotone globalization of \cite{Raydan1997},
and the limited-memory quasi-Newton method L-BFGS. Both are preconditioned by
$$P=v_s\bA\bA^t+v_n\bbI,\qquad v_s=\frac1N\sum_{j=1}^N q_j(1-q_j)(b-a)^2,\quad
v_n=\frac{(d-c)^2}{4\gamma},$$
which is the Hessian \eqref{hess} at $\blambda=\bzero$ with the pixelwise
variances replaced by their mean ($v_s=h_s^2$ when $q_j=\frac12$, and $\gamma=1$
for the unweighted problem). When $\bA$ is circulant, $P$ is diagonalized by
the DFT, with eigenvalues $v_s|\hat K(k)|^2+v_n$, so applying $P^{-1}$ or
$P^{-1/2}$ costs one pair of FFTs. For non-circulant operators (non-periodic
boundaries, truncated or incomplete data) we use the same formula with $\bA\bA^t$
replaced by its periodic approximation on the data grid. In the spectral
gradient method the search direction is $-P^{-1}\nabla\Sigma$ and the step length
is the preconditioned Barzilai--Borwein step $\langle\boldsymbol s,P\boldsymbol s\rangle/
\langle\boldsymbol s,\boldsymbol g\rangle$, where $\boldsymbol s$ and $\boldsymbol g$ are the
differences of successive iterates and gradients. L-BFGS is applied to
$\boldsymbol m\mapsto\Sigma(P^{-1/2}\boldsymbol m)$, that is, in the variables
$\boldsymbol m=P^{1/2}\blambda$. Both iterations stop when
$\|\bA\bx+\be-\by\|/\|\by\|<10^{-6}$. Newton--CG based on \eqref{hess}, with $P$
as preconditioner, is a further alternative that we did not use.


To avoid overflow, $\phi$ and $\phi'$ must be evaluated in the form \eqref{tanh}, using
$\ln(2\cosh u)=|u|+\ln\big(1+e^{-2|u|}\big)$. Since the conditioning of \eqref{hess} deteriorates as
components approach their bounds, convergence slows down when the data are close to violating
\eqref{feas}; a natural starting point is $\blambda=\bzero$, or the Tikhonov multiplier from
\eqref{tikh2}.

\section{Numerical experiments}\label{sec:experiments}

\subsection{Setup}\label{sec:setup}

\paragraph{Methods} We compare three versions of the entropic method with the classical methods
discussed by \cite{Bertero2022}:
\begin{itemize}
\item \emph{Entropic (box)}: the method as stated, with no tuning; the regularization is implied
by the boxes (Section~\ref{sec:tikhonov}).
\item \emph{Entropic (discrepancy $\gamma$)}: the weighted version $\Psi_s+\gamma\Psi_n$ of
Section~\ref{sec:tikhonov}(a), with $\gamma$ chosen so that $\|\be^*\|=\sigma\sqrt{N}$
(discrepancy principle). It needs the noise level, like discrepancy-based Tikhonov.
\item \emph{Entropic (oracle $\gamma$)}: $\gamma$ chosen to minimize the true error.
\item Tikhonov/Wiener regularization \eqref{wiener} (closed form in the circulant case, conjugate
gradients otherwise) with oracle $\alpha$ and with $\alpha$ from the discrepancy principle, followed
by clipping to $[a,b]$. Tikhonov followed by clipping is the essential baseline. 
All Tikhonov variants use the same default image as the
entropic method.
\item Projected Landweber \citep{Eicke1992} with oracle and discrepancy stopping.
\item Richardson--Lucy \citep{Richardson1972,Lucy1974}, when positivity is the relevant constraint,
with oracle stopping.
\item Total variation with the box constraint \citep{Rudin1992}, $\min\frac12\|\bA\bx-\by\|^2+\mu\,\mathrm{TV}(\bx)$
over $[a,b]^N$, solved by the Chambolle--Pock primal--dual algorithm~\cite{chambolle2011},  with oracle $\mu$.
\item Gerchberg--Papoulis with a box constraint \citep{Gerchberg1974,Papoulis1975} for band-limited
data, with oracle stopping.
\end{itemize}
Oracle-tuned methods use the true signal to choose their parameter; they give upper bounds on what
these methods achieve in practice, and are therefore demanding baselines.

\paragraph{Forward operators} Unless stated otherwise, the blur is a Gaussian
point spread function, normalized to unit sum; its ``width'' is its standard
deviation in pixels. The operators are applied with the FFT and never formed.
\begin{itemize}
\item Camera image (Sections \ref{sec:52}-\ref{sec:53}), transmittance mask and point sources
(Section \ref{sec:56}): $128\times128$ images, periodic convolution (block-circulant
$\bA$) with width 2 pixels (camera, mask) and 1.5 pixels (point sources).
\item Band-limited data (Section \ref{sec:54}): signals of length 256 and the circulant
ideal low-pass operator that keeps the DFT coefficients with $|k|\le16$
($\bA$ is an orthogonal projector of rank 33).
\item Truncated and missing data (Section \ref{sec:55}): the unknown lives on a
$160\times160$ domain, is blurred periodically with width 3 pixels, and only
the central $128\times128$ pixels are observed, so $\bA=\bS\bC$ is a
$128^2\times160^2$ matrix; in the second case the rows corresponding to 30\%
of randomly chosen pixels and to six detector rows are also removed.
\item Barcodes and spectra (Section \ref{sec:56}): 1D signals of lengths 500 and 1024,
linear convolution with zero boundary conditions (Toeplitz $\bA$), with widths
4 and 6 pixels (barcodes) and 12.3 pixels (spectra), the kernels being
truncated at about four widths.
For the point-source experiment,
the object consists of 40 point sources at random pixels, with amplitudes
uniformly distributed in $[0.3,1]$, plus a faint extended source (a Gaussian
of amplitude $0.15$ and width $12.8$ pixels), on a zero background.
\end{itemize}

\paragraph{Data} The noise has standard deviation $\sigma=\ell\cdot\mathrm{rms}(\bA\bx^\dagger)$ with
$\ell\in\{1\%,5\%,10\%\}$, where $\bx^\dagger$ is the true signal. It is Gaussian, uniform, or
quantization noise; the latter has step $\Delta=\sqrt{12}\,\sigma$, so all three have the same
standard deviation. The signal box is the physical range ($[0,1]$ unless stated otherwise). The
default image is $\mu=\mathrm{mean}(\by)$ (Section~\ref{sec:default}). The noise box is exact for
bounded noise ($d=-c=\Delta/2$ or $\sqrt3\sigma$). For Gaussian noise it is $d=-c=\kappa\sigma$ with
$\kappa=\sqrt{2\ln N}$, which is about $4.4$ for $N=128^2$; see Section~\ref{sec:robust} for why
$\kappa=3$ is not enough.

\paragraph{Metrics} We report the relative restoration error $\|\bx-\bx^\dagger\|/\|\bx^\dagger\|$,
PSNR and SSIM, the percentage of components outside $[a,b]$, run times and iteration counts. For
barcodes we also report the module (bit) error rate after thresholding, and for spectra the number
of recovered peaks.

\paragraph{Solver} Unless stated otherwise, the dual is minimized by
preconditioned L-BFGS (Section~\ref{sec:numerics}), with stopping tolerance
$10^{-6}$ and at most 5000 iterations; see Section~\ref{sec:solver} for the
comparison with the preconditioned and unpreconditioned spectral gradient
method.

\subsection{The Tikhonov limit}\label{sec:52}
\begin{figure}[htb]
\centering
\includegraphics[width=0.42\textwidth]{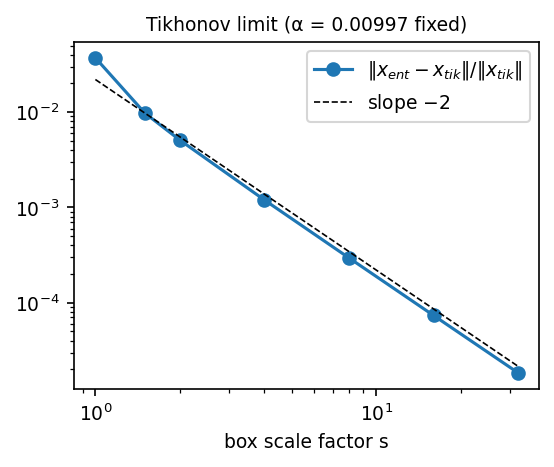}\hfill
\includegraphics[width=0.52\textwidth]{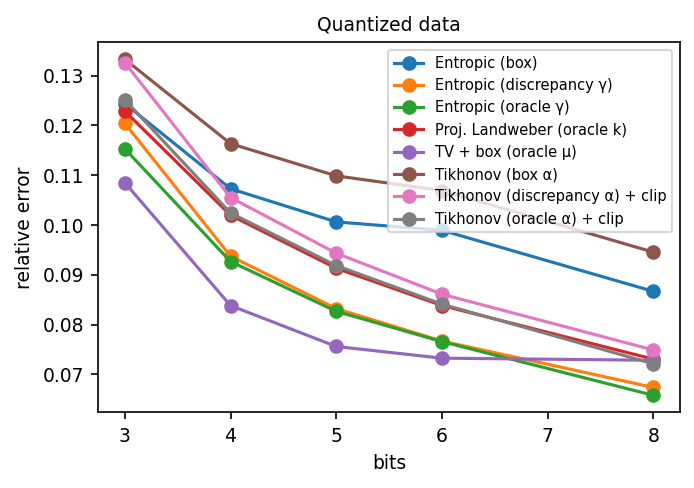}
\caption{Left: distance between the entropic and the Tikhonov solutions with the same $\alpha$, as
both boxes are widened by a factor $s$; slope $-2$ as predicted by Section~\ref{sec:tikhonov}.
Right: deconvolution of data quantized to $B$ bits (relative error).}\label{fig:tikh}
\end{figure}

As a check of Section~\ref{sec:tikhonov}, we widened both boxes by a factor $s$ around their
midpoints, which keeps $\alpha=(h_n/h_s)^2$ fixed (camera image, uniform noise $5\%$). The relative
distance between the entropic and the Tikhonov solutions is $3.7\cdot10^{-2}$ for the physical box
($s=1$) and decreases as $s^{-2}$, down to $1.8\cdot10^{-5}$ for $s=32$ (Figure~\ref{fig:tikh}).
Over the same range the error of the entropic solution increases from $0.102$ to the Tikhonov value
$0.113$: here the box is worth about 10\%.

\subsection{The linear regime: benchmark over noise type and level}\label{sec:53}

Table~\ref{tab:bench} reports the results for the camera image (Gaussian PSF of width 2 pixels,
periodic boundary conditions). This image has few pixels at the bounds, so the problem is mostly in
the linear regime, where Section~\ref{sec:tikhonov} predicts that the entropic method behaves like
Tikhonov regularization. This is what we observe:
\begin{itemize}
\item TV with oracle parameter is the best method in all nine cases, as expected for a
piecewise-smooth image.
\item The untuned entropic method is within $-6\%$ to $+33\%$ of oracle Tikhonov with clipping. It
falls clearly behind only for Gaussian noise at $5\%$ and $10\%$, where it over-regularizes
(see below).
\item With $\gamma$ from the discrepancy principle, the entropic method beats oracle Tikhonov with
clipping in eight of the nine cases (by $1\%$ to $12\%$). It also beats discrepancy-based Tikhonov,
projected Landweber and Richardson--Lucy in all cases except quantization noise at $10\%$.
\item Unconstrained Tikhonov leaves up to $4\%$ of the pixels outside $[0,1]$ even on this image.
\end{itemize}

\begin{table}[htb]
\centering\small
\caption{Relative error, camera image, periodic blur. Best value per column in bold.}\label{tab:bench}
\resizebox{\textwidth}{!}{\begin{tabular}{lccccccccc}
\hline
 & \multicolumn{3}{c}{Gaussian} & \multicolumn{3}{c}{uniform} & \multicolumn{3}{c}{quantization}\\
Method & 1\% & 5\% & 10\% & 1\% & 5\% & 10\% & 1\% & 5\% & 10\% \\\hline
Entropic (box)            & .0796 & .1100 & .1600 & .0908 & .1020 & .1097 & .1000 & .1077 & .1295\\
Entropic (discr.\ $\gamma$) & .0808 & .1003 & .1163 & .0777 & .0939 & .1058 & .0794 & .1093 & .1421\\
Entropic (oracle $\gamma$)  & .0793 & .1002 & .1163 & .0770 & .0934 & .1053 & .0790 & .1017 & .1259\\
Tikhonov (oracle) + clip  & .0846 & .1052 & .1207 & .0852 & .1059 & .1209 & .0869 & .1106 & .1357\\
Tikhonov (discr.) + clip  & .0862 & .1053 & .1208 & .0865 & .1059 & .1209 & .0892 & .1200 & .1519\\
Proj.\ Landweber (oracle) & .0841 & .1036 & .1152 & .0846 & .1040 & .1149 & .0864 & .1090 & .1320\\
Richardson--Lucy (oracle) & .0836 & .1026 & .1142 & .0837 & .1028 & .1142 & .0858 & .1094 & .1348\\
TV + box (oracle)         & \textbf{.0735} & \textbf{.0856} & \textbf{.0967} & \textbf{.0739} & \textbf{.0854} & \textbf{.0956} & \textbf{.0741} & \textbf{.0920} & \textbf{.1229}\\\hline
\end{tabular}}
\end{table}

The degradation for Gaussian noise is the most important practical finding of this section. To be
feasible (Proposition~\ref{P:exist}), the noise box must contain the largest noise sample, which
requires $\kappa\approx4.4$. Through Section~\ref{sec:tikhonov}, this box implies a regularization
parameter about $\kappa^2\approx19$ times larger than the one that matches the noise variance. For
example, at $5\%$ Gaussian noise the box gives $\alpha=0.065$, while oracle Tikhonov selects
$\alpha=0.026$. For Gaussian noise the weight $\gamma$ of Section~\ref{sec:tikhonov}(a) is therefore
not optional. The oracle values $\gamma\approx3$--$4$ found here are much smaller than $\kappa^2$,
because the effective prior variance of the image differs from $q(1-q)(b-a)^2$. For bounded noise
the box is exact and the untuned method is already reasonably well calibrated.

\paragraph{Coarsely quantized data} When the data are recorded with $B$ bits, the noise is exactly
bounded by $\Delta/2$ (Figure~\ref{fig:tikh}, right).
\begin{itemize}
\item For $B=3,\dots,8$, the entropic method with discrepancy $\gamma$ beats every linear and
projected method: oracle Tikhonov with clipping, discrepancy Tikhonov with clipping, and oracle
projected Landweber. For example, at 6 bits its error is $0.077$ against $0.084$.
\item It also beats oracle TV at 8 bits ($0.067$ against $0.073$). TV remains better for coarser
quantization.
\end{itemize}

\subsection{Band-limited kernel: out-of-band extrapolation}\label{sec:54}

\begin{figure}[htb]
\centering
\includegraphics[width=\textwidth]{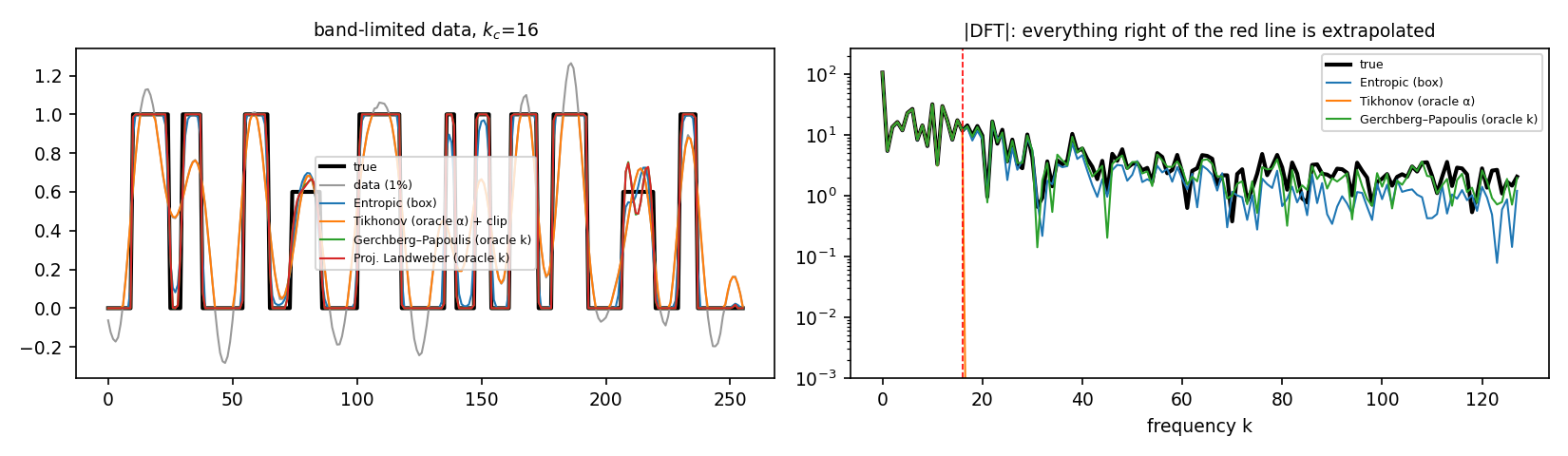}
\caption{Band-limited data ($k_c=16$, noise $1\%$). Right: modulus of the DFT; everything to the
right of the dashed line is extrapolated.}\label{fig:band}
\end{figure}

Next we use an ideal low-pass kernel that keeps the frequencies $|k|\le16$ of a length-256 signal,
whose values are mostly at the bounds 0 and 1. Equivalently, only the low-frequency DFT coefficients
are measured. All linear methods return a band-limited estimate: their out-of-band error is $1.00$,
or $0.94$ after clipping. The constrained methods extrapolate (Figure~\ref{fig:band},
Table~\ref{tab:nonlin}).
\begin{itemize}
\item The entropic method with oracle $\gamma$ is the most accurate method at noise levels $1\%$
and $5\%$, with errors $0.092$ and $0.159$. Gerchberg--Papoulis and projected Landweber obtain
$0.094$ and $0.164$; Tikhonov with clipping obtains $0.40$.
\item Its out-of-band error is $0.22$ and $0.38$, against $0.23$ and $0.39$ for Gerchberg--Papoulis.
\item The untuned and discrepancy-tuned versions also extrapolate (out-of-band error $0.31$ at
$1\%$), but they over-regularize and are less accurate ($0.159$ and $0.127$).
\end{itemize}
The dual remained strictly convex and the solver converged although $\bA\bA^t$ is singular, as
predicted in Section~\ref{sec:interp}.

\subsection{Non-periodic boundaries, truncated and missing data}\label{sec:55}

\begin{figure}[htb]
\centering
\includegraphics[width=\textwidth]{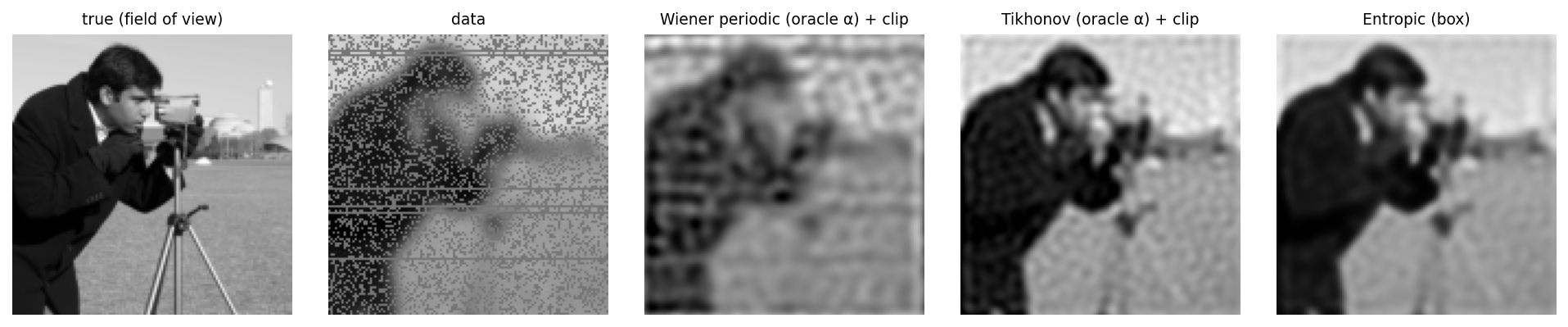}
\caption{Truncated data with $30\%$ missing pixels and six dead rows (1\% noise).}\label{fig:missing}
\end{figure}

Here the scene is larger than the field of view, and the data are the central $128\times128$ crop of
the blurred scene (PSF of width 3 pixels, $1\%$ Gaussian noise). The entropic method, Tikhonov
(solved by conjugate gradients) and projected Landweber all use the correct rectangular operator.
The classical approach instead applies the periodic Wiener filter to the crop.
\begin{itemize}
\item The periodic model produces boundary artifacts: the error of the periodic Wiener filter is
$0.156$.
\item The entropic method attains $0.110$ to $0.112$. The other correct-model methods attain
$0.116$ to $0.117$.
\item With $30\%$ of the pixels missing plus six dead rows, the entropic error hardly changes
($0.110$ to $0.114$), while the periodic Wiener filter applied to mean-filled data reaches $0.264$
(Figure~\ref{fig:missing}).
\end{itemize}
Most of the gain over the periodic Wiener filter comes from using the correct operator. The point
is that the entropic method handles that operator with no change at all, since it never
diagonalizes $\bA$.

\subsection{Objects with hard bounds}\label{sec:56}

Table~\ref{tab:nonlin} collects the cases where many components sit at the bounds, which is the
nonlinear regime of Section~\ref{sec:interp}.

\begin{table}[htb]
\centering\small
\caption{Relative error in the nonlinear regime. Mask: binary transmittance mask; stars: point
sources on a dark background; barcode: PSF width 6 pixels, module width 5 pixels; spectrum:
noise $5\%$; truncated: non-periodic data, without and with missing pixels; band: band-limited
data, noise $1\%$. A dash means not applicable or not run. Best value per column in bold.}\label{tab:nonlin}
\resizebox{\textwidth}{!}{\begin{tabular}{lcccccccccc}
\hline
 & \multicolumn{2}{c}{Mask} & \multicolumn{2}{c}{Stars} & \multicolumn{2}{c}{Barcode} & Spectrum & \multicolumn{2}{c}{Truncated} & Band\\
Method & 1\% & 5\% & 1\% & 5\% & 5\% & 10\% & 5\% & full & missing & 1\%\\\hline
Entropic (box)            & .027 & .112 & .207 & .364 & .518 & .569 & .315 & .112 & .114 & .159\\
Entropic (discr.\ $\gamma$) & .026 & \textbf{.050} & .271 & .465 & .378 & .453 & .324 & \textbf{.110} & \textbf{.110} & .127\\
Entropic (oracle $\gamma$)  & \textbf{.026} & \textbf{.050} & .207 & .307 & .300 & .391 & .279 & -- & -- & \textbf{.092}\\
Tikhonov (oracle) + clip  & .056 & .094 & .618 & .677 & .441 & .483 & .390 & .116 & .117 & .400\\
Tikhonov (discr.) + clip  & .060 & .096 & .651 & .699 & .480 & .516 & .432 & .117 & .118 & --\\
Proj.\ Landweber (oracle) & .034 & .053 & .338 & .386 & \textbf{.295} & \textbf{.370} & .358 & .116 & .117 & .094\\
Richardson--Lucy (oracle) & .056 & .089 & \textbf{.199} & \textbf{.260} & .469 & .509 & \textbf{.227} & -- & -- & --\\
TV + box (oracle)         & .036 & .053 & .616 & .616 & .397 & .411 & .393 & .117 & .120 & .151\\
Gerchberg--Papoulis (oracle) & -- & -- & -- & -- & -- & -- & -- & -- & -- & .094\\\hline
\end{tabular}}
\end{table}

\paragraph{Transmittance mask} At $1\%$ noise the untuned entropic method is the best method:
its error is $0.027$, against $0.034$ for projected Landweber, $0.036$ for TV and $0.056$ for
Tikhonov with clipping. Unconstrained Tikhonov leaves $43\%$ of the pixels outside $[0,1]$. At
$5\%$ the box over-regularizes, and the discrepancy rule for $\gamma$ fixes it: the error is $0.050$,
the best of all methods, slightly ahead of oracle projected Landweber and oracle TV ($0.053$).

\begin{figure}[htb]
\centering
\includegraphics[width=\textwidth]{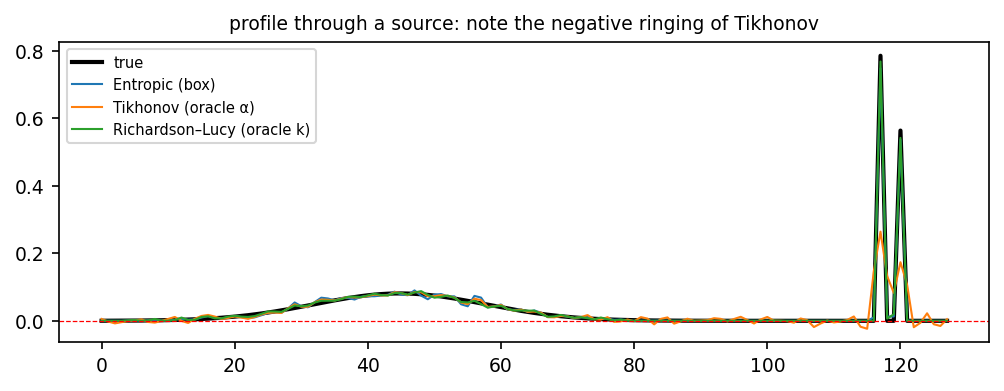}
\caption{One horizontal row of the reconstructions of the point-source image
(1\% noise): true object (black), entropic method (box only),
Tikhonov with oracle $\alpha$ (not clipped) and Richardson--Lucy with oracle
stopping. The smooth bump on the left is a faint extended source and the two
spikes on the right are point sources. The Tikhonov solution oscillates around
each source and takes negative values; the
entropic solution cannot, since by \eqref{repsol1.1} every component lies
strictly inside the box $(0,1)$.}\label{fig:stars}
\end{figure}

\paragraph{Point sources on a dark background} This is where Tikhonov and TV fail: their errors
are $0.62$ to $0.68$, and Tikhonov produces negative ringing around each source
(Figure~\ref{fig:stars}). The positivity-based methods do much better.
\begin{itemize}
\item Richardson--Lucy, the natural method for this kind of object, is the best ($0.199$ and
$0.260$), closely followed by the untuned entropic method at $1\%$ ($0.207$).
\item At $5\%$ the entropic method obtains $0.307$ with oracle $\gamma$.
\item The discrepancy rule for $\gamma$ does not work here: it selects $\gamma<1$, which means less
regularization, and degrades the result to $0.27$ and $0.47$. For sparse objects on a dark background
the untuned version is preferable.
\end{itemize}

\paragraph{Barcodes} For a 1D binary signal with module width 5 pixels, a strong blur (PSF width
6 pixels) and zero boundary conditions, oracle projected Landweber has the smallest error. The
entropic method with oracle $\gamma$ achieves the lowest bit error rate at $10\%$ noise ($0.04$,
against $0.05$ for projected Landweber, $0.06$ for TV and $0.11$ for Tikhonov). With the discrepancy
rule its bit error rates are $0.04$ and $0.10$. The untuned version fails at $5\%$ and $10\%$, again
because the Gaussian noise box over-regularizes.

\begin{figure}[htb]
\centering
\includegraphics[width=\textwidth]{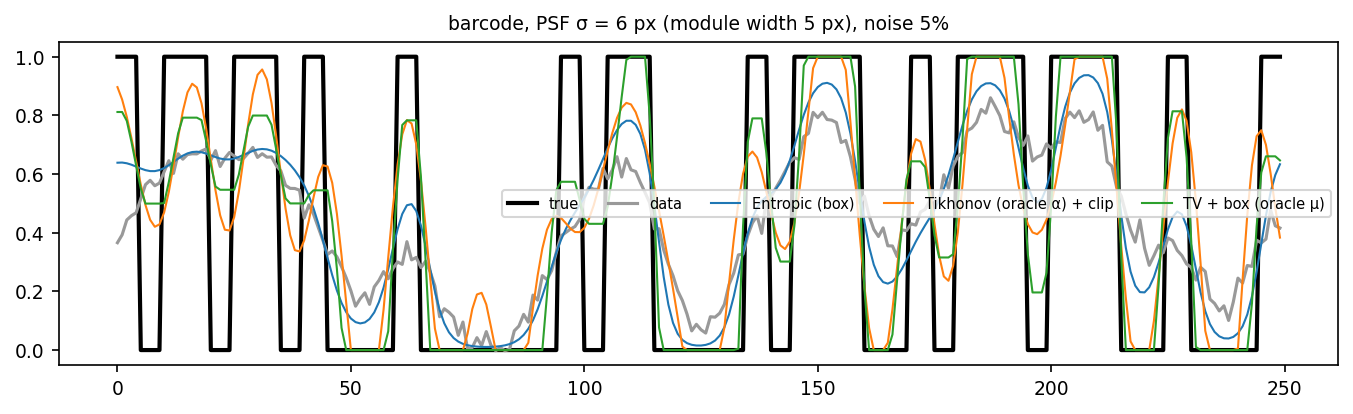}
\caption{Barcode, PSF width 6 pixels, noise $5\%$.}\label{fig:barcode}
\end{figure}

\paragraph{Spectroscopy} The signal consists of nine Lorentzian peaks, some of them overlapping,
observed through a broader Gaussian instrument response with zero boundary conditions and the box
$[0,1.2]$.
\begin{itemize}
\item Richardson--Lucy has the smallest error ($0.215$ to $0.251$). The entropic method is second
($0.232$ to $0.380$ untuned, $0.223$ to $0.310$ with oracle $\gamma$).
\item The entropic method recovers all nine peaks at $1\%$ and $5\%$ noise without any spurious
peak, and eight of nine at $10\%$.
\item Oracle Tikhonov finds 18 to 21 peaks, most of them artifacts of ringing.
\end{itemize}

\begin{figure}[htb]
\centering
\includegraphics[width=\textwidth]{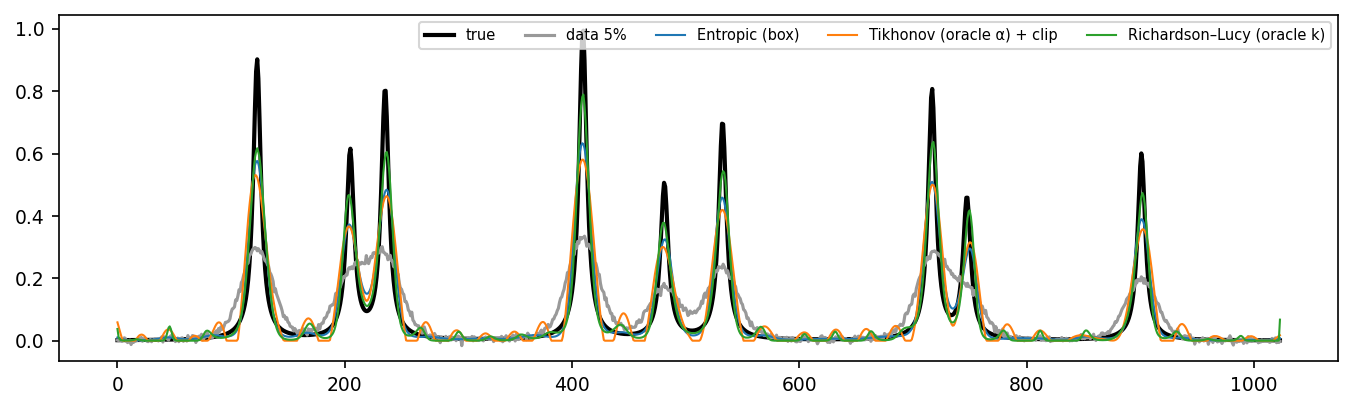}
\caption{Spectroscopy, noise $5\%$.}\label{fig:spectrum}
\end{figure}

\subsection{Robustness and diagnostics}\label{sec:robust}

\begin{figure}[htb]
\centering
\includegraphics[width=0.48\textwidth]{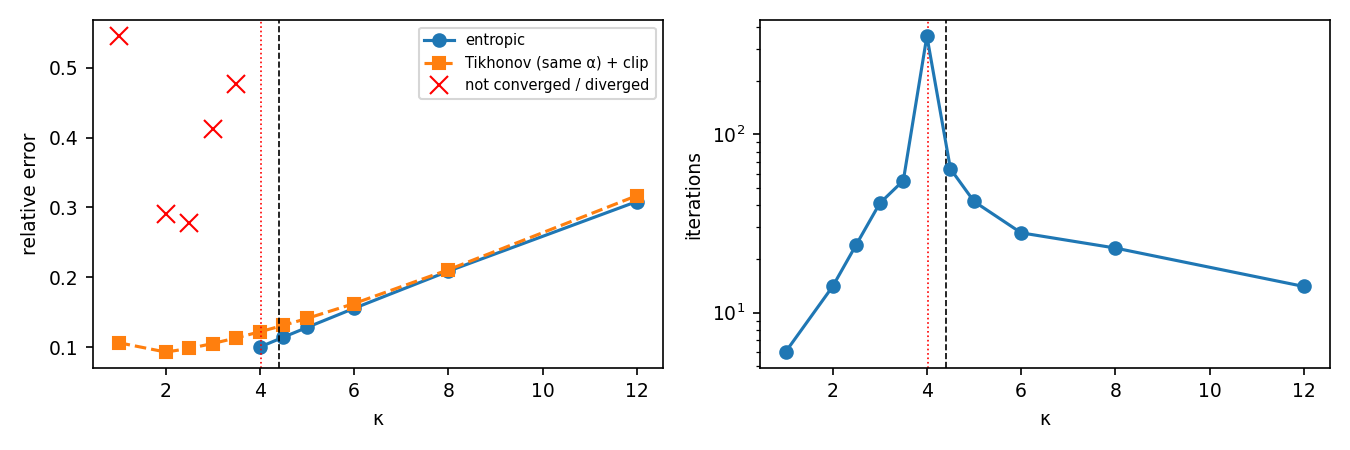}\hfill
\includegraphics[width=0.48\textwidth]{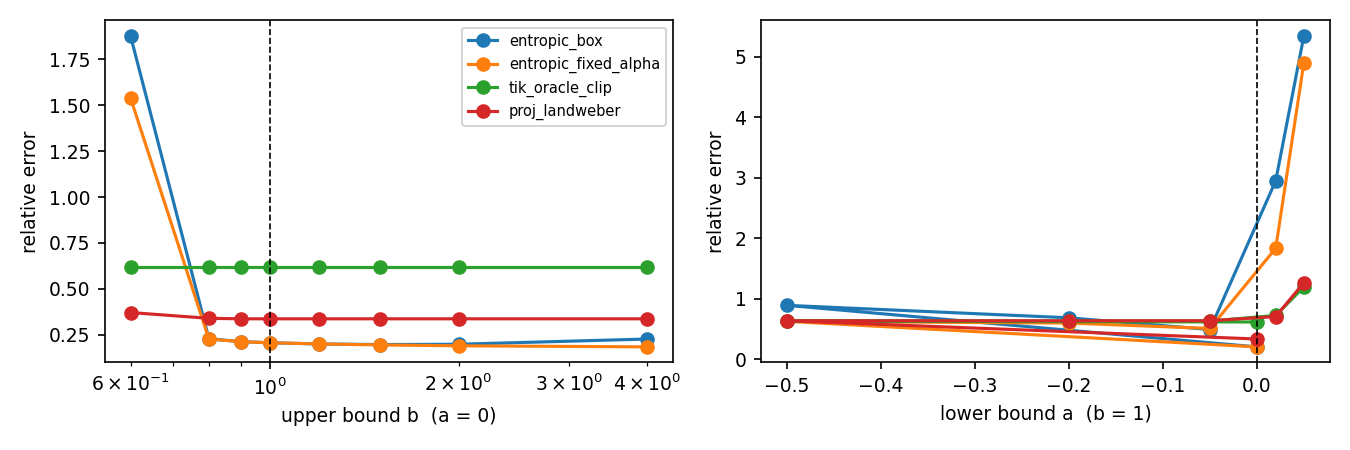}
\caption{Left: error and iterations as functions of the noise-box half-width $\kappa\sigma$ (dashed
line: $\kappa=\sqrt{2\ln N}$). Right: misspecified signal bounds.}\label{fig:robust}
\end{figure}

\paragraph{Noise box} We varied $\kappa$ in $[c,d]=[-\kappa\sigma,\kappa\sigma]$ for the mask at
$5\%$ Gaussian noise (Figure~\ref{fig:robust}, left).
\begin{itemize}
\item For $\kappa\le3.5$ the feasibility condition \eqref{feas} fails, the dual is unbounded below
and the solver diverges. This confirms that $\kappa\approx3$, often used for Gaussian noise, is
unsafe when $N\sim10^4$.
\item At $\kappa=4$ the error is lowest ($0.100$, against $0.122$ for Tikhonov with the same
$\alpha$ followed by clipping).
\item Beyond that the error grows with $\kappa$, because $\alpha$ grows.
\end{itemize}

\paragraph{Signal bounds} We misspecified the bounds for the point-source field
(Figure~\ref{fig:robust}, right).
\begin{itemize}
\item Overestimating the upper bound is harmless: the error is $0.197$ to $0.228$ for
$b\in[1,4]$. With $\gamma$ adjusted to keep $\alpha$ fixed it even improves, to $0.185$ at $b=4$.
\item An upper bound slightly below $\max\bx^\dagger$ costs little ($0.229$ at $b=0.8$), but a much
smaller one makes the problem infeasible ($b=0.6$).
\item The lower bound is critical for this object. Relaxing $a=0$ to $a=-0.05$ raises the error from
$0.207$ to $0.49$, and a positive $a$ makes the problem infeasible. For sparse objects, positivity at
exactly the background level is the information that the method exploits.
\end{itemize}

\begin{figure}[htb]
\centering
\includegraphics[width=\textwidth]{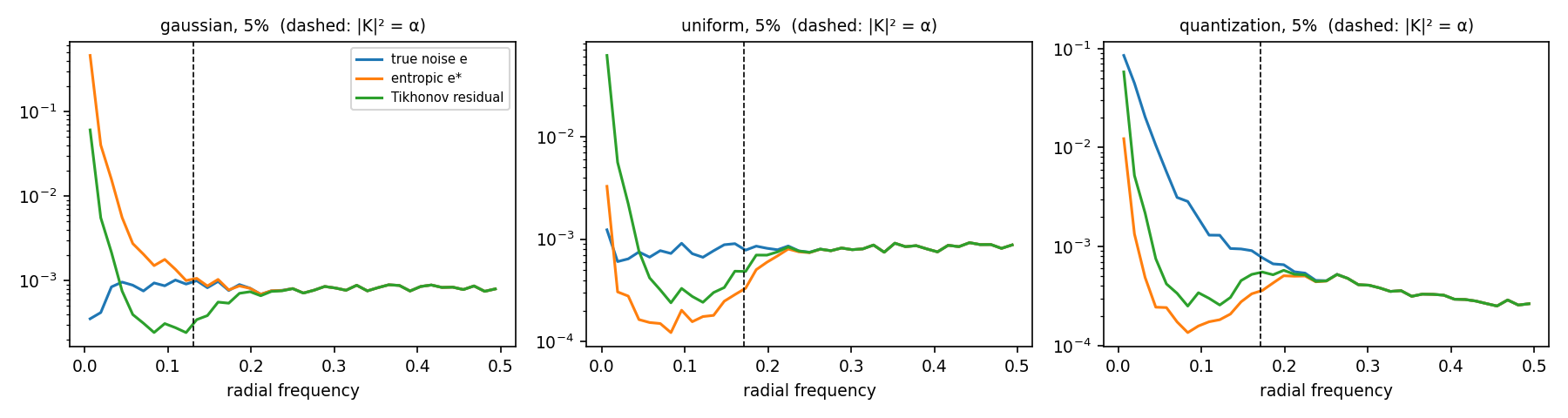}
\caption{Radially averaged power spectra of the true noise, of $\be^*$ and of the Tikhonov residual
(noise $5\%$). Dashed: frequency where $|\hat K|^2=\alpha$.}\label{fig:noise}
\end{figure}

\paragraph{What $\be^*$ contains} As discussed in Section~\ref{sec:interp}, $\be^*$ is the residual,
and how closely it follows the true noise depends on how well the regularization is calibrated
(Figure~\ref{fig:noise}).
\begin{itemize}
\item For uniform noise, where the box is exact, $\be^*$ correlates with the true noise better than
the Tikhonov residual does ($0.95$ to $0.98$, against $0.93$ to $0.94$).
\item For quantization noise the correlation is $0.70$ to $0.83$, against $0.62$ to $0.81$.
\item For Gaussian noise with the box-implied $\alpha$ the correlation drops to $0.67$ to $0.92$, and
$\|\be^*\|$ exceeds the noise norm by up to $43\%$: the residual absorbs high-frequency signal
components where $|\hat K|^2\lesssim\alpha$, as predicted.
\end{itemize}
The recovered $\be^*$ is thus a meaningful noise estimate when the noise box is a faithful model,
and a residual otherwise.

\subsection{Solver performance}\label{sec:solver}

Table~\ref{tab:solver} compares the spectral gradient method of
Section~\ref{sec:numerics} without and with the preconditioner $P$, and L-BFGS
with $P$.
\begin{itemize}
\item The preconditioner reduces the number of spectral gradient iterations by a factor of 4 to 20.
\item When many components sit at the bounds (point sources), the Hessian \eqref{hess} degenerates.
The spectral gradient method then stalls at a relative residual of $3\cdot10^{-4}$ after 5000
iterations, whereas L-BFGS converges in 1339 iterations. Both reach the same solution.
\item A single solve takes between $0.05$ and $5$ seconds on a laptop-class CPU for $128\times128$
images.
\item Choosing $\gamma$ by the discrepancy principle requires 10 to 20 solves (tens of seconds in our
implementation). Warm starts would reduce this.
\end{itemize}

\begin{table}[htb]
\centering\small
\caption{Iterations and time (s) to reach $\|\bA\bx+\be-\by\|/\|\by\|<10^{-6}$ (maximum 5000 iterations).}\label{tab:solver}
\resizebox{\textwidth}{!}{\begin{tabular}{lcccccc}
\hline
 & \multicolumn{2}{c}{BB} & \multicolumn{2}{c}{BB + precond.} & \multicolumn{2}{c}{L-BFGS + precond.}\\
Problem & it. & s & it. & s & it. & s\\\hline
Camera, quantization 5\%   & 1943 & 5.30 & 97 & 0.24 & 62 & 0.23\\
Camera, Gaussian 5\%       & 139 & 0.30 & 23 & 0.05 & 21 & 0.08\\
Mask, Gaussian 1\%         & 399 & 0.95 & 110 & 0.30 & 57 & 0.27\\
Point sources, Gaussian 1\% & $>$5000 & 13.7 & $>$5000 & 15.8 & 1339 & 5.35\\\hline
\end{tabular}}
\end{table}

\subsection{Discussion}\label{sec:discussion}

The experiments confirm the picture of Section~\ref{sec:interp}.
\begin{enumerate}[(a)]
\item In the linear regime the entropic method is essentially Tikhonov regularization with an
interpretable parameter. With a discrepancy-based weight $\gamma$ it is slightly better than oracle
Tikhonov, but it does not compete with TV on piecewise-smooth images.
\item Its strengths appear where they were predicted:
\begin{itemize}
\item objects with many components at the bounds (transmittance masks, where it is the best method
tested);
\item band-limited data, where it matches or improves on Gerchberg--Papoulis and projected
Landweber in extrapolating missing frequencies;
\item non-periodic, truncated and incomplete data, which it handles with no change because it
never diagonalizes $\bA$;
\item data with exactly bounded noise, such as quantization, where the noise box is exact and the
recovered $\be^*$ is a genuine noise estimate.
\end{itemize}
\item For positive sparse objects (point sources, spectra) it is competitive with Richardson--Lucy
and far better than Tikhonov and TV, but Richardson--Lucy, which is matched to that structure, is
better still.
\item For Gaussian noise, the coupling between the noise box and the regularization parameter
(Section~\ref{sec:tikhonov}(a)) has a real cost. A feasible box over-regularizes by a factor of
about $\kappa^2$, so the weight $\gamma$ must be tuned. The discrepancy principle works for images
and barcodes but not for sparse objects on a dark background; a reliable automatic rule for $\gamma$
is the main open practical question.
\end{enumerate}

\section{Conclusions}\label{sec:conclusion}

We have presented an entropic deconvolution method that recovers the signal and the noise jointly, under box
constraints on both. The method reduces to a smooth, strictly convex, unconstrained dual problem in $N$ variables; it is a nonlinear,
locally re-weighted extension of Tikhonov/Wiener filtering, to which it reduces when the bounds are
inactive. Because it uses the forward operator only through matrix--vector products, it applies
unchanged to non-circulant, rectangular and incomplete forward operators. The numerical experiments
show clear gains over the classical linear methods, and gains or parity with constrained iterative
methods, in the nonlinear regime and for non-periodic or incomplete data. They also show that for
Gaussian noise the regularization implied by the noise box must be corrected by a weight. Future work
includes automatic selection of $\gamma$, warm-started continuation in $\gamma$, Poisson noise models,
and edge-preserving reference measures.

\appendix
\section{Bregman divergence, a comparison and the quadratic approximation}
For notational convenience consider the one variable case of the objective function \eqref{obj1.1}:
$$\psi(s)=\frac{s-a}{b-a}\ln\frac{s-a}{b-a}+\frac{b-s}{b-a}\ln\frac{b-s}{b-a}$$
and define the induced Bregman divergence $\delta_\psi:(a,b) \times (a,b)\to\bbR$ by:
\begin{equation}\label{breg1}
\delta_\psi(x,y)=\psi(x)-\psi(y) -(x-y)\psi'(y).
\end{equation}
Since $\psi(x)$ is   continuously differentiable to any order, we have $x>y$:
$$\psi(x)-\psi(y) -(x-y)\psi'(y)=\int_y^x(x-s)\psi''(s)ds,$$
with a similar identity for the case $x<y.$ Since, on the one hand, strict convexity amounts to $\psi''(s)>0$ in $(a,b)$
and then $\delta_\psi(x,y)>0$ and $\delta_\psi(x,y)=0$ if and only if $x=y.$ Observe now that for $x\in(a,b)$ we have $(x-a)(b-x)\leq (b-a)^2/4,$ and therefore
$$\psi''(x)=\frac{1}{(x-a)(b-x)} \geq \frac{4}{(b-a)^2}.$$
Therefore, inserting in the integral above, and recall that $h_s=(b-a)/2$ and $h_n=(d-c)/2$, we obtain the inequality
$$\delta_\psi(x,y)\geq \frac{4}{(b-a)^2}\int_y^x(x-s)ds = 2\bigg(\frac{x-y}{b-a}\bigg)^2.$$
Vectorizing this inequality, we have for $\Psi_s(\bx)$:
\begin{equation}\label{breg2}
\delta_s(\bx,\by) = \Psi_s(\bx)-\Psi_s(\by)-\langle\bx-\by,\nabla\Psi_s(\by)\rangle \geq \frac{2}{h_s^2}\|\bx-\by\|^2.
\end{equation}
And there is a similar inequality for the divergence induced by $\Psi_n$;
in particular, since at $y=m_s=(a+b)/2$ we have $\psi'(m_s)=0,$ particularizing \eqref{breg2} at the center of the box $\cK_s$
we obtain:
\begin{equation}\label{bre3}
\delta_s(\bx, m_s\bone) = \Psi_s(\bx)-\Psi_s(m_s\bone)\geq \frac{2}{h_s^2}\|\bx-m_s\bone\|^2
\end{equation}
Besides providing lower bounds, the right hand side yields the second order expansion of the objective function used in Section
\ref{sec:tikhonov} to relate the Tikhonov regularization approach to the entropic approach.
Clearly, mutatis mutandis, we obtain the full comparison (expansion):
$$\delta(\bz,\bm)=\Psi(\bz)-\Psi(\bm) \geq \frac{2}{h_s^2}\|\bx-m_s\bone\|^2+\frac{2}{h_n^2}\|\be-m_n\bone\|^2.$$
Similarly, if $\bz^o$ is any other possible solution satisfying $\bA_e\bz^o=\by$, then:
$$\Psi(\bz^o)-\Psi(\bz^*) \geq \frac{2}{h_s^2}\|\bx^o-\bx^*\|^2+\frac{2}{h_n^2}\|\be^o-\be^*\|^2.$$
Since $\bz_{lin}$ does not necessarily satisfy the constraint $\bA_e\bz_{lin}$ exactly, we only have:
$$\Psi(\bz_{lin})-\Psi(\bz^*)-\langle(\bA_e\bz_{lin}-\by),\blambda^*\rangle\geq \frac{2}{h_s^2}\|\bx_{lin}-\bx^*\|^2+\frac{2}{h_n^2}\|\be_{lin}-\be^*\|^2.$$
To verify this, we only need to recall that $\nabla\Psi(\bz^*)=\bA_e^t\blambda^*.$

\section*{Declarations}

\paragraph{Funding.}
A. Arratia was supported by grant PID2025-173091NB-I00, Ministerio de Ciencia, Innovacion y Universidades, Spain. H. Gzyl was partially supported as visiting researcher at UPC by grant PID2022-143299OB-I00 (EyeAI), Agencia Estatal De Investigaci\'on, Spain.

\paragraph{Competing interests.}
The authors have no competing interests to declare that are
relevant to the content of this article.

\paragraph{Data availability.}
No external data sets were used. All test signals and images are
synthetic or standard test images distributed with the scikit-image library,
and can be regenerated with the code described below.

\paragraph{Code availability.}
The Python code that reproduces all numerical results, tables and
figures is provided as supplementary material and is publicly available at
GitHub: \url{https://github.com/argimiroa/Entropic\_Deconvolution.git}

\paragraph{Author contributions.}
 A.A. and H.G. conceived the method and
developed the theory; A.A. carried out the numerical experiments; both authors
wrote and approved the manuscript.

\end{document}